\documentclass{article}
\usepackage{spconf,amsmath,amssymb,graphicx}
\usepackage{xcolor}
\usepackage{booktabs}
\usepackage{multirow}
\usepackage{placeins}
\usepackage[checkfloat,nospread,noshrink]{flushend}
\usepackage{float}

\usepackage{xcolor}

\usepackage{soul}
\usepackage{algorithm}
\usepackage{algorithmic}

\newif\ifreview
\reviewtrue                  

\ifreview

\else

\fi
\makeatletter
\renewcommand{\@makecaption}[2]{%
  \vskip 4pt
  \setbox\@tempboxa\hbox{#1. #2}%
  \ifdim \wd\@tempboxa >\hsize
    #1. #2\par
  \else
    \hbox to\hsize{\hfil\box\@tempboxa\hfil}%
  \fi}
\let\spconfbibliography\thebibliography
\renewcommand{\thebibliography}[1]{%
  \spconfbibliography{#1}%
  \setlength{\itemsep}{0pt}%
  \setlength{\parsep}{0pt}%
  \setlength{\topsep}{2pt}%
}
\makeatother

\title{Posterior-Geometric Primal-Dual Diffusion for Inverse Problems}
\name{Huanzhe Wei, Cindy Duan, George Webber}
\address{School of Biomedical Engineering and Imaging Sciences\\
King's College London, London, United Kingdom\\}
\begin{document}
\ninept
\raggedbottom
\setlength{\abovedisplayskip}{3pt plus 1pt minus 1pt}
\setlength{\belowdisplayskip}{3pt plus 1pt minus 1pt}
\setlength{\abovedisplayshortskip}{2pt plus 1pt minus 1pt}
\setlength{\belowdisplayshortskip}{3pt plus 1pt minus 1pt}
\maketitle
\suppressfloats[t]
\begin{abstract}
Diffusion models have recently emerged as powerful learned priors for inverse problems, with efficient solvers developed under sampling-based and optimization-based frameworks, the latter including maximum a posteriori (MAP) estimation and plug-and-play (PnP) methods. Existing methods typically apply data consistency updates in Euclidean geometry, even though the diffusion denoising posterior is strongly anisotropic, which can disrupt prior-consistent structures, causing local artifacts. We propose \textbf{PG-Diff}, a posterior-geometric primal-dual diffusion framework that uses the denoising-posterior covariance to define the local geometry for the explicit data-consistency step, while dual feedback propagates prior-measurement discrepancies across reverse steps. Specifically, the measurement gradient is preconditioned by the denoising covariance, which allows stronger corrections along uncertain directions while suppressing perturbations where the diffusion prior is confident, thereby better preserving image structure. Experiments across linear and nonlinear inverse problems demonstrate that PG-Diff improves reconstruction quality and structural preservation while reducing local artifacts compared with state-of-the-art diffusion-based inverse solvers.
\end{abstract}
\begin{keywords}
Posterior-geometric sampling, diffusion models, inverse problems, primal-dual optimization
\end{keywords}
\section{Introduction}
\label{sec:intro}

\begin{figure}[t]
    \centering
    \includegraphics[width=0.92\columnwidth]{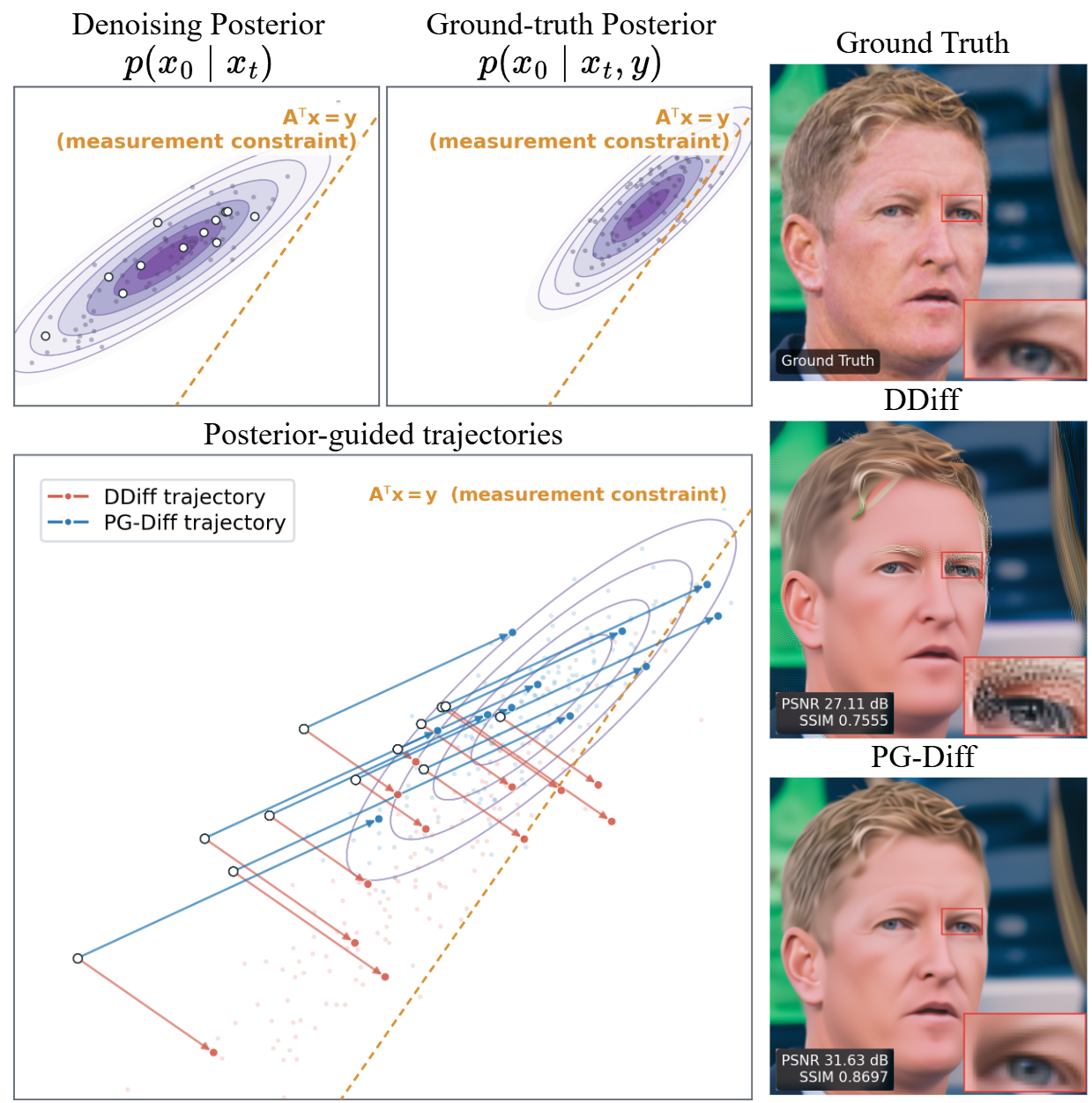}
    \caption{\textbf{Left}: A 2D Gaussian example comparing Euclidean and posterior-geometric corrections against the analytically conditioned posterior $p(x_0\mid x_t,y)$. PG-Diff follows the posterior covariance geometry. \textbf{Right}: Nonlinear deblurring, where PG-Diff reduces local artifacts and better preserves image structure than DDiff.}
    \label{fig:toy_model}
\end{figure}

Inverse problems seek to recover underlying signals from incomplete or
corrupted measurements. These problems are often ill-posed, as solutions
may be non-unique or highly sensitive to measurement noise
\cite{kaipio2005statistical}.
Recently, pretrained diffusion models have emerged as powerful learned
priors for addressing these problems. Such methods typically alternate a denoising step to align with the learned prior and a measurement-consistency step to promote agreement between reconstructions and observed data \cite{song2022medical,chung2023dps,kawar2022ddrm,wang2023ddnm,song2023pigdm}.
Existing methods such as diffusion posterior sampling (DPS) use the Tweedie posterior mean \cite{efron2011tweedie,chung2023dps} as a
point estimate of the clean image (denoising step) and backpropagate the measurement
discrepancy through the denoiser (measurement step). However, these diffusion-model-based posterior sampling methods have limitations where errors introduced at early reverse steps can propagate through the trajectory and are difficult to correct \cite{zhang2025daps}.

These limitations have motivated approaches that more explicitly decouple
measurement consistency from diffusion-prior refinement.
DiffPIR embeds a pretrained diffusion denoiser into a plug-and-play
half-quadratic splitting (HQS) framework, alternating between measurement-consistency
optimization and diffusion-based denoising \cite{zhu2023diffpir}.
DAPS decouples consecutive noise levels by performing Langevin-based posterior refinement at each annealing stage, allowing the reconstruction to make larger corrections to errors accumulated during earlier reverse steps \cite{zhang2025daps}.
However, it requires a large number of Markov Chain Monte Carlo (MCMC) iterations at each annealing stage, resulting in substantial computational cost.
Alternatively, the alternating direction method of multipliers (ADMM) framework decouples the diffusion prior and data consistency through primal-dual optimization, as shown in ADMMDiff and dual ascent diffusion inverse solver DDiff \cite{zhang2025admmdiff,kim2026ddiff}. ADMMDiff and DDiff showed that incorporating a dual variable (Lagrange multiplier) into the reverse diffusion process can mediate discrepancies between the diffusion prior and data-consistency updates, improving reconstruction quality. However, these methods do not explicitly account for the anisotropic structure of the denoising posterior and apply Euclidean measurement-gradient updates. 
Such updates can move the reconstruction away from high-density regions of the measurement-conditioned denoising posterior, disrupting the underlying image geometry and ultimately leading to local artifacts in the final reconstruction (Fig.~\ref{fig:toy_model}).

Existing covariance-aware methods use posterior covariance primarily to improve approximations of diffusion conditioning or the likelihood score \cite{boys2024tmpd,peng2024covariance,hamidi2024cadps}. PG-Diff instead uses the covariance to determine the direction of an explicit measurement-consistency optimization step. Specifically, it replaces Euclidean descent $-g_t$ with posterior-geometric direction $-\Sigma_t g_t$, and embeds this update within the dual-ascent framework \cite{kim2026ddiff}.
DDiff provides the corresponding primal-dual baseline, while TMPD provides a representative covariance-aware diffusion baseline. Our formulation applies to differentiable linear and nonlinear forward operators.

Building upon the primal-dual framework \cite{kim2026ddiff}, the contributions of the proposed \textbf{PG-Diff} can be summarized as follows:
\begin{itemize}
\setlength{\itemsep}{2pt}
\setlength{\parsep}{0pt}
\item We formulate measurement correction as steepest descent under the posterior-induced Mahalanobis geometry, aligning the correction direction with the local geometry of the denoising posterior.
\item We derive a matrix-free approximation of the posterior-geometric update using the higher-order Tweedie identity \cite{manor2024posterior}, enabling the required covariance action to be computed efficiently via a Jacobian-vector product without explicitly constructing the high-dimensional covariance matrix.
\item We demonstrate the effectiveness of PG-Diff across linear and nonlinear inverse problems, showing improved reconstruction with fewer local artifacts compared with state-of-the-art diffusion-based inverse solvers.
\end{itemize}

\section{Preliminaries}
\label{sec:preliminaries}
In the inverse problems we consider, we observe
$y = \mathcal{A}(x_0) + n$, where $n \sim \mathcal{N}(0, \sigma_y^2 I)$ and $\mathcal{A}\colon \mathbb{R}^d \to \mathbb{R}^m$ is a known 
differentiable forward operator that may be linear or nonlinear. 
This defines the likelihood 
$p(y \mid x_0) = \mathcal{N}(y; \mathcal{A}(x_0), \sigma_y^2 I)$,
which, together with a prior $p_0$, yields the posterior
$p(x_0 \mid y) \propto p(y \mid x_0)p_0(x_0)$.

We model the prior $p_0$ using a diffusion model, which learns 
to reverse a process that gradually perturbs clean samples 
$x_0 \sim p_0$ into noise. In the variance-preserving (VP)
setting, the noisy state at time $t$ is given by \cite{ho2020ddpm,song2021sde}
\begin{equation}
    x_t
    =
    \sqrt{\bar{\alpha}_t}x_0
    +
    \sqrt{1-\bar{\alpha}_t}\,\varepsilon,
    \qquad
    \varepsilon\sim\mathcal{N}(0,I).
    \label{eq:forward_diffusion}
\end{equation}
where $\bar{\alpha}_t$ controls the retained signal level. 
In the continuous-time
score-based formulation, the corresponding forward process defines a family of
noisy marginal distributions $\{p_t\}_{t\in[0,T]}$ through
\begin{equation}
    \mathrm{d}x_t=f(t)x_t\,\mathrm{d}t+g(t)\,\mathrm{d}w_t,
\end{equation}
where $f(t)$ and $g(t)$ are the drift and diffusion coefficients, respectively,
and $w_t$ is a standard Wiener process. The associated reverse-time SDE 
from $T$ to $0$ can be described as \cite{song2021sde}:
\begin{equation}\label{eq:unconditional_diffusion}
    \mathrm{d}x_t
    =\left[f(t)x_t-g(t)^2\nabla_{x_t}\log p_t(x_t)\right]\mathrm{d}t
    +g(t)\,\mathrm{d}\bar{w}_t,
\end{equation}
where $\bar{w}_t$ denotes a Wiener process in reverse time. A pretrained diffusion model can be used to approximate the unconditional score as
$s_\theta(x_t,t)\approx\nabla_{x_t}\log p_t(x_t)$.

To condition the reverse process (\ref{eq:unconditional_diffusion}) on
$y$ and hence sample from the posterior $p(x_0 \mid y)$, we must replace the unconditional score in Eq.~\eqref{eq:unconditional_diffusion} with the posterior score:
\begin{equation}
    \mathrm{d}x_t
    =\left[f(t)x_t-g(t)^2\nabla_{x_t}\log p_t(x_t\mid y)\right]\mathrm{d}t
    +g(t)\,\mathrm{d}\bar{w}_t.
\end{equation}

By Bayes' rule, the posterior score $\nabla_{x_t}\log p_t(x_t\mid y)$ is the
sum of the unconditional score $\nabla_{x_t}\log p_t(x_t)$ and the likelihood
score $\nabla_{x_t}\log p_t(y\mid x_t)$. The pretrained diffusion model provides
the unconditional score, whereas the likelihood score is generally intractable
\cite{chung2023dps}. 
The difficulty therefore lies in representing the denoising posterior
$p_t(x_0\mid x_t)$. Most existing methods characterize the denoising posterior only through its mean, estimated from the learned score \(s_\theta(x_t,t)\) via Tweedie's formula \cite{efron2011tweedie}:
\begin{equation}
    \widehat{x}_{0,t}
    =
    \frac{x_t+(1-\bar{\alpha}_t)s_\theta(x_t,t)}
         {\sqrt{\bar{\alpha}_t}}
    \approx \mathbb{E}[x_0\mid x_t].
    \label{eq:tweedie_mean}
\end{equation}

Methods like DPS replace
$p_t(x_0\mid x_t)$ with a Dirac mass centered at $\widehat{x}_{0,t}$ \cite{chung2023dps}.

\section{Method}
\label{sec:method}

Diffusion-based inverse solvers can also be interpreted from a MAP
optimization perspective. Introducing an auxiliary variable $z$ gives
\begin{equation}
    \min_{x,z}\;
    \ell(x)+\mathcal{R}_{\mathrm{DM}}(z)
    \quad \mathrm{s.t.}\quad x=z,
    \label{eq:split_formulation}
\end{equation}
where $\ell(x)=-\log p(y\mid x)$ denotes a differentiable measurement loss and
$\mathcal{R}_{\mathrm{DM}}$ represents the diffusion prior. The variable
$x$ therefore denotes the measurement-consistent estimate, whereas
$z$ denotes the prior-refined estimate. We follow the primal-dual splitting and dual-ascent recursion of DDiff \cite{kim2026ddiff}.

PG-Diff modifies the geometry of the primal measurement-consistency update while retaining the remaining primal-dual recursion.
At reverse timestep $t$, the diffusion model first produces the prior-refined estimate
$z_t = \hat{x}_{0,t}(x_t)$, and the dual-corrected state is
\begin{equation}
    v_t = z_t - u_t.
\end{equation}
Writing $g_t = \nabla \ell(v_t)$, a Euclidean measurement update follows the direction $-g_t$.
PG-Diff instead uses the posterior-geometric direction $-\Sigma_t g_t$ to get the measurement-corrected estimate $x_{0,t}$, where
\begin{equation}
    \Sigma_t = \operatorname{Cov}(x_0 \mid x_t)
\end{equation}
is the denoising-posterior covariance.

Using the VP parameterization in \eqref{eq:forward_diffusion}, the corrected
clean estimate is returned directly to the reverse trajectory using the same transition as DDiff
\begin{equation}
x_{t-1}=
\sqrt{\bar{\alpha}_{t-1}}\!\left(x_{0,t}+u_t\right)
+\sqrt{1-\bar{\alpha}_{t-1}-\sigma_t^2}\,\widehat{\varepsilon}_t
+\sigma_t\xi_t,
\label{eq:unified_reverse}
\end{equation}
where $\widehat{\varepsilon}_t=
(x_t-\sqrt{\bar{\alpha}_t}\,x_{0,t})/
\sqrt{1-\bar{\alpha}_t}$ is the noise implied by the corrected clean estimate,
and $\xi_t\sim\mathcal{N}(0,I)$.
The parameter $\sigma_t$ specifies the stochasticity of the reverse transition,
with $\sigma_t=0$ corresponding to DDIM and the standard posterior noise
scale corresponding to DDPM \cite{ho2020ddpm,song2021ddim}. The dual
variable is then updated (as in DDiff) by
\begin{equation}
    u_{t-1}
    =
    u_t+x_{0,t}-z_t.
    \label{eq:unified_dual}
\end{equation}
\subsection{Euclidean data-consistency geometry}

For the Gaussian measurement model used in our experiments, we define the measurement loss as
\begin{equation}
    \ell(v_t)=\|\mathcal A(v_t)-y\|_2^2/(2\sigma_y^2).
\end{equation}
The local measurement gradient is
\begin{equation}
    g_t
    =
    \nabla \ell(v_t)
    =
    \frac{1}{\sigma_y^2}
    J_{\mathcal A}(v_t)^\top
    \bigl(\mathcal A(v_t)-y\bigr),
    \label{eq:measurement_gradient}
\end{equation}
where $J_{\mathcal A}(v_t)\in\mathbb{R}^{m\times d}$ denotes the Jacobian of
forward operator $\mathcal A$ at $v_t$. For a linear operator,
$J_{\mathcal A}(v_t)=\mathcal A$.
For a small perturbation $d_t$, the first-order variation of the measurement
loss is
\begin{equation}
    \ell(v_t+d_t)
    \approx
    \ell(v_t)+g_t^\top d_t.
    \label{eq:measurement_local_linearization}
\end{equation}
Under Euclidean geometry, the steepest-descent direction follows the negative
measurement gradient \cite{boyd2004convex}. With Euclidean normalization,
this gives
\begin{equation}
    d_{t,\mathrm E}
    =
    -\frac{g_t}{\|g_t\|_2},
    \qquad g_t\neq 0.
    \label{eq:euclidean_steepest_direction}
\end{equation}
We set $d_{t,\mathrm E}=0$ when $g_t=0$. This geometry treats all
perturbation directions equally and does not account for the anisotropic
uncertainty of the denoising posterior.

\subsection{Posterior-geometric data consistency}
To incorporate this uncertainty into measurement correction, we define the
denoising-posterior covariance
\begin{align}
    \Sigma_t(x_t)
    &= \operatorname{Cov}(x_0\mid x_t)
    = \mathbb E\!\left[
        (x_0-\mu_t)(x_0-\mu_t)^\top
        \mid x_t
      \right] \notag\\
    &= \sum_{i=1}^{d}
       \lambda_{t,i}e_{t,i}e_{t,i}^\top \quad,\label{eq:posterior_covariance_eigendecomposition}
\end{align}
where $\mu_t=\mathbb E[x_0\mid x_t]$, $\{e_{t,i}\}$ are orthonormal principal
directions, and eigenvalues $\lambda_{t,i}$ quantify the posterior variance along each
direction. Small eigenvalues indicate directions in which the diffusion
posterior is confident, whereas large eigenvalues indicate greater uncertainty.

We write $\Sigma_t=\Sigma_t(x_t)$ and assume $\Sigma_t\succ0$.
The quadratic cost $\|d\|_{\Sigma_t^{-1}}^2=d^\top\Sigma_t^{-1}d$
defines a local Mahalanobis geometry \cite{mahalanobis1936generalised},
penalizing perturbations more strongly along posterior-confident directions.
Minimizing the linearized measurement loss with a Mahalanobis quadratic penalty yields a posterior-geometric descent direction
\cite{boyd2004convex}. We then normalize this direction in the Euclidean norm:
\begin{equation}
\begin{aligned}
\widetilde d_{t,\mathrm{PG}}
&=\underset{d}{\operatorname{argmin}}
\left\{g_t^\top d+\frac12d^\top\Sigma_t^{-1}d\right\}\\
&=-\Sigma_tg_t
=-\sum_{i=1}^{d}\lambda_{t,i}(e_{t,i}^\top g_t)e_{t,i},\\
d_{t,\mathrm{PG}}
&=\frac{\widetilde d_{t,\mathrm{PG}}}
{\|\widetilde d_{t,\mathrm{PG}}\|_2}
=-\frac{\Sigma_tg_t}{\|\Sigma_tg_t\|_2}.
\end{aligned}
\label{eq:posterior_geometric_direction}
\end{equation}
We set $d_{t,\mathrm{PG}}=0$ when $g_t=0$. The covariance gives greater
relative weight to gradient components along uncertain directions.
Euclidean normalization preserves this direction while allowing $\gamma_t$
to control the update length.

The resulting measurement-corrected estimate is
\begin{equation}
    x_{0,t}
    =
    v_t+\gamma_t d_{t,\mathrm{PG}}
    =
    v_t-\gamma_t
    \frac{\Sigma_tg_t}{\|\Sigma_tg_t\|_2}.
\end{equation}

\subsection{Matrix-free covariance--gradient products}

For the VP Gaussian corruption process defined in
Eq.~\eqref{eq:forward_diffusion}, the higher-order Tweedie identity expresses
the conditional posterior covariance through the Jacobian of the posterior
mean \cite{manor2024posterior}:
\begin{equation}
    \Sigma_t(x_t)
    =
    \frac{1-\bar{\alpha}_t}{\sqrt{\bar{\alpha}_t}}
    \frac{
        \partial\,\mathbb E[x_0\mid x_t]
    }{
        \partial x_t
    }
    \label{eq:higher_order_tweedie}
\end{equation}
In practice, we approximate the exact posterior mean
$\mathbb E[x_0\mid x_t]$ with the diffusion-model estimate
$\widehat{x}_{0,t}$ from Eq.~\eqref{eq:tweedie_mean}, yielding the local covariance proxy
\begin{equation}
    \widehat{\Sigma}_t(x_t)
    =
    \frac{1-\bar{\alpha}_t}{\sqrt{\bar{\alpha}_t}}
    J_{\widehat{x}_{0,t}}(x_t),
    \qquad
    J_{\widehat{x}_{0,t}}(x_t)
    =
    \frac{\partial\widehat{x}_{0,t}}{\partial x_t} .
    \label{eq:posterior_covariance_proxy}
\end{equation}

The geometric correction in
Eq.~\eqref{eq:posterior_geometric_direction} requires the covariance only
through its product with the measurement gradient. Using
Eq.~\eqref{eq:posterior_covariance_proxy}, this product is approximated by
$\widehat{\Sigma}_t(x_t)g_t$,
which can be evaluated as a single Jacobian-vector product without explicitly
constructing the full covariance matrix. Algorithm~\ref{alg:pgdiff} summarizes the full procedure.

\begin{algorithm}[t]
\caption{PG-Diff: posterior-geometric primal--dual diffusion}
\label{alg:pgdiff}
\small
\begin{algorithmic}[1]
\REQUIRE $y$, $\mathcal{A}$, $s_\theta$, $T$, $t_0$, $\{\bar{\alpha}_t, \sigma_t, \gamma_t\}_{t=1}^{T}$
\STATE $x_T \sim \mathcal{N}(0, I)$, \ $u_T \gets 0$
\FOR{$t = T, \dots, 1$}
  \STATE $z_t \gets \hat{x}_{0,t}(x_t)$
         \COMMENT{prior denoising (5)}
  \STATE $v_t \gets z_t - u_t$
         \COMMENT{dual correction (7)}
  \STATE $g_t \gets \nabla \ell(v_t)$
         \COMMENT{measurement gradient (12)}
  \STATE $h_t \gets \frac{1-\bar{\alpha}_t}{\sqrt{\bar{\alpha}_t}}\, J_{\hat{x}_{0,t}}(x_t)\, g_t$
         \COMMENT{$\hat{\Sigma}_t g_t$ via JVP (19)}
  \STATE $x_{0,t} \gets v_t - \gamma_t\, h_t / \|h_t\|_2$
         \COMMENT{PG data consistency (17)}
  \STATE $\hat{\varepsilon}_t \gets (x_t - \sqrt{\bar{\alpha}_t}\, x_{0,t}) / \sqrt{1-\bar{\alpha}_t}$
         \COMMENT{implied noise (9)}
  \STATE $\xi_t \gets \mathcal{N}(0, I)$ if $t > t_0$, else $\xi_t \gets 0$
  \STATE $x_{t-1} \gets \sqrt{\bar{\alpha}_{t-1}}\,(x_{0,t} + u_t)
         + \sqrt{1-\bar{\alpha}_{t-1}-\sigma_t^2}\,\hat{\varepsilon}_t + \sigma_t \xi_t$
  \STATE $u_{t-1} \gets u_t + x_{0,t} - z_t$
         \COMMENT{dual update (10)}
\ENDFOR
\RETURN $x_0$
\end{algorithmic}
\end{algorithm}

\section{Experiments and results}

\begin{figure*}[!t]
    \centering
    \includegraphics[width=0.90\textwidth,trim=0 12.7bp 0 10.5bp,clip]{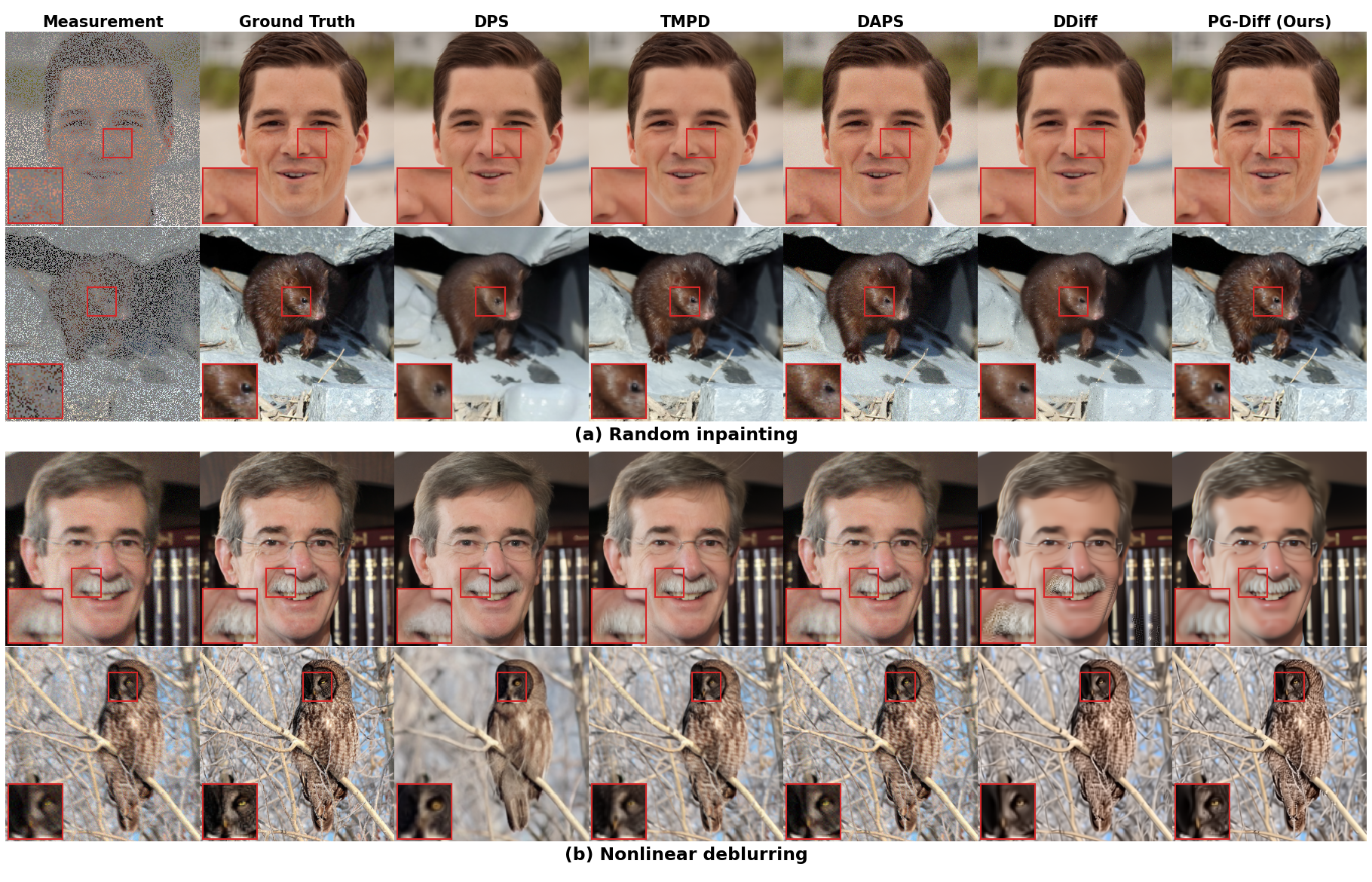}
    \caption{Reconstructions on FFHQ and ImageNet for \textbf{(a)} random inpainting and \textbf{(b)} nonlinear deblurring ($\sigma_y=0.05$). Red boxes indicate enlarged regions. PG-Diff reduces artifacts while preserving details.}
    \label{fig:comparison}
\end{figure*}
\subsection{Experimental setup}
Following established evaluation protocols for diffusion-based inverse problem
solvers \cite{chung2023dps, kim2026ddiff}, we randomly select
100 validation images from FFHQ \cite{ffhq} and ImageNet \cite{imagenet} datasets. Reconstruction quality is
evaluated using peak signal-to-noise ratio (PSNR), structural similarity index
(SSIM) \cite{wang2004ssim}, and learned perceptual image patch similarity
(LPIPS) \cite{zhang2018lpips}.
We consider four inverse problems. The linear tasks include random inpainting with 70\% missing pixels and motion deblurring, whereas the nonlinear tasks include
nonlinear deblurring and high-dynamic-range reconstruction with a $\times2$
dynamic range. All measurements include Gaussian noise ($\sigma_y=0.05$). We compare PG-Diff with DPS \cite{chung2023dps}, DAPS \cite{zhang2025daps},
DDiff \cite{kim2026ddiff}, and the covariance-aware TMPD \cite{boys2024tmpd}. For nonlinear tasks, we extend TMPD using a local linearization of the forward
operator at the denoised estimate. All hyperparameters are optimized according to the original papers, and all experiments are conducted on a single NVIDIA RTX 5090 GPU.
\subsection{Results Analysis}
\begin{table}[!b]
\centering
\caption{Quantitative comparison on FFHQ and ImageNet, averaged over
100 images ($\sigma_y=0.05$). Arrows indicate better performance;
\textbf{bold} and \underline{underlining} mark best and second-best results.}
\label{tab:main_results}
\normalsize
\setlength{\tabcolsep}{3pt}
\renewcommand{\arraystretch}{0.92}
\begin{tabular}{@{}lcccccc@{}}
\toprule
&
\multicolumn{3}{c}{FFHQ} &
\multicolumn{3}{c}{ImageNet} \\
\cmidrule(lr){2-4}
\cmidrule(lr){5-7}
Method
& PSNR$\uparrow$ & SSIM$\uparrow$ & LPIPS$\downarrow$
& PSNR$\uparrow$ & SSIM$\uparrow$ & LPIPS$\downarrow$ \\
\midrule

\multicolumn{7}{l}{\textit{Linear: random inpainting 70\% missing pixels}} \\
DPS              & 23.93 & 0.477 & 0.368 & 21.07 & 0.355 & 0.409 \\
TMPD          & 29.81 & 0.811 & 0.192 & 24.98 & 0.656 & 0.301 \\
DAPS             & 29.53 & 0.778 & \underline{0.189} & 25.32 & \underline{0.677} & \underline{0.296} \\
DDiff            & \underline{30.22} & \underline{0.825} & 0.204 & \textbf{25.88} & 0.672 & 0.298 \\
\textbf{PG-Diff} & \textbf{31.51} & \textbf{0.893} & \textbf{0.171} & \underline{25.79} & \textbf{0.689} & \textbf{0.291} \\

\midrule
\multicolumn{7}{l}{\textit{Linear: motion deblurring}} \\
DPS              & 27.66 & 0.709 & 0.198 & 23.23 & 0.614 & 0.319 \\
TMPD          & 29.01 & 0.793 & 0.182 & 25.35 & 0.696 & 0.246 \\
DAPS             & \textbf{29.78} & \underline{0.799} & 0.173 & \underline{26.34} & \underline{0.722} & \textbf{0.231} \\
DDiff            & 28.92 & 0.783 & \underline{0.166} & 24.38 & 0.599 & 0.240 \\
\textbf{PG-Diff} & \underline{29.69} & \textbf{0.810} & \textbf{0.162} & \textbf{26.55} & \textbf{0.731} & \underline{0.233} \\

\midrule
\multicolumn{7}{l}{\textit{Nonlinear: nonlinear deblurring}} \\
DPS              & 25.32 & 0.655 & 0.261 & 28.49 & 0.701 & 0.278 \\
TMPD          & 21.31 & 0.489 & 0.532 & 24.11 & 0.498 & 0.398 \\
DAPS             & 28.79 & 0.772 & 0.176 & 27.35 & 0.723 & 0.231 \\
DDiff            & \underline{31.24} & \underline{0.854} & \underline{0.119} & \underline{29.76} & \underline{0.799} & \underline{0.201} \\
\textbf{PG-Diff} & \textbf{32.33} & \textbf{0.886} & \textbf{0.113} & \textbf{30.01} & \textbf{0.835} & \textbf{0.178} \\

\midrule
\multicolumn{7}{l}{\textit{Nonlinear: HDR reconstruction ($\times2$)}} \\
DPS              & 25.81 & 0.794 & 0.166 & 22.71 & 0.724 & 0.267 \\
TMPD          & 23.69 & 0.676 & 0.301 & 21.23 & 0.671 & 0.287 \\
DAPS             & \underline{27.41} & 0.847 & 0.162 & 26.32 & \underline{0.825} & 0.170 \\
DDiff            & 27.01 & \underline{0.875} & \underline{0.128} & \underline{26.51} & 0.809 & \underline{0.106} \\
\textbf{PG-Diff} & \textbf{27.99} & \textbf{0.897} & \textbf{0.125} & \textbf{26.52} & \textbf{0.839} & \textbf{0.102} \\

\bottomrule
\end{tabular}%
\end{table}
We first used the two-dimensional linear Gaussian toy model in
Fig.~\ref{fig:toy_model} to isolate the effect of posterior-geometric
measurement correction. We define the denoising posterior as
$p(x_0\mid x_t)=\mathcal{N}(\mu_t,\Sigma_t)$ with an anisotropic covariance
$\Sigma_t$, and instantiate the general forward operator as
$\mathcal A(x_0)=A^\top x_0$, where $A\in\mathbb R^{d\times m}$ and
$y=\mathcal A(x_0)+\epsilon$ with
$\epsilon\sim\mathcal{N}(0,\sigma_y^2I)$.
Because both distributions are Gaussian, the ground-truth conditional posterior
$p(x_0\mid x_t,y)=\mathcal{N}(\mu_{t\mid y},\Sigma_{t\mid y})$ was obtained
analytically by Gaussian conditioning, with
$K=\Sigma_tA(A^\top\Sigma_tA+\sigma_y^2I)^{-1}$,
$\mu_{t\mid y}=\mu_t+K(y-A^\top\mu_t)$, and
$\Sigma_{t\mid y}=\Sigma_t-KA^\top\Sigma_t$.
As a result, PG-Diff trajectories remain closer to the high-density regions of the analytic ground-truth posterior than those produced by Euclidean updates. This provides a geometric interpretation of why PG-Diff better preserves plausible structures in the image reconstruction experiments.

Table \ref{tab:main_results} summarizes the quantitative results. PG-Diff achieves the best overall performance in most settings, especially when the forward operator is nonlinear. For reconstruction time on FFHQ inpainting, PG-Diff takes 53.86 s per image, compared with 21.53 s for DDiff, 501.36 s for DAPS and 476.41 s for TMPD. The additional Jacobian-vector product makes PG-Diff 2.5× slower than DDiff, but it remains about an order of magnitude faster than DAPS and TMPD. As shown in Fig.~\ref{fig:comparison}, incorporating a dual variable substantially suppresses the prior-driven hallucinations observed in DPS by better reconciling the diffusion prior with measurement consistency. TMPD performs well on linear inverse problems, but its locally linearized extension yields lower reconstruction quality on nonlinear tasks in our experiments. Nevertheless, DDiff still produces localized artifacts and oversmooths fine details, whereas PG-Diff yields more faithful reconstructions with improved structural preservation.

\begin{table}[!t]
    \centering
    \caption{
        Component ablation on FFHQ random inpainting with 70\% missing pixels.
        The best result in each column is shown in bold.
    }
    \label{tab:component_ablation}
    \setlength{\tabcolsep}{3.3pt}
    \renewcommand{\arraystretch}{0.94}
    \normalsize
    \begin{tabular}{lcccc}
        \toprule
        Method
        & Posterior geometry
        & Dual
        & PSNR $\uparrow$
        & SSIM $\uparrow$
        \\
        \midrule
        DDiff-HQS (no $u$)
        & $\times$
        & $\times$
        & 23.79
        & 0.473
        \\

        DDiff-HQS + PG
        & $\checkmark$
        & $\times$
        & 23.91
        & 0.493
        \\

        DDiff
        & $\times$
        & $\checkmark$
        & 30.22
        & 0.825
        \\

        PG-Diff
        & $\checkmark$
        & $\checkmark$
        & \textbf{31.51}
        & \textbf{0.893}
        \\
        \bottomrule
    \end{tabular}
\end{table}

\subsection{Ablation study}
Table~\ref{tab:component_ablation} evaluates the individual contributions of posterior geometry and dual-variable feedback within the same DDiff solver family. Here, DDiff-HQS denotes DDiff with the dual variable $u$ disabled. Incorporating posterior geometry into DDiff-HQS yields only modest improvements in PSNR and SSIM when no dual variable is used.
In contrast, applying posterior geometry within DDiff improves the PSNR from 30.22 to 31.51 and the SSIM from 0.825 to 0.893. These results highlight the complementary roles of the two components. 

\section{Conclusion}

We introduced PG-Diff, a posterior-geometric primal-dual diffusion framework
for solving linear and nonlinear inverse problems. By preconditioning the measurement
gradient with the denoising-posterior covariance and combining this with dual
feedback, PG-Diff improves reconstruction quality while better preserving
structure and reducing local artifacts.
\clearpage
\flushend
\section{Compliance with Ethical Standards}
This study consists of numerical simulations and computational experiments using the publicly available FFHQ \cite{ffhq} and ImageNet \cite{imagenet} datasets. No new human or animal experiments were conducted, and ethical approval was not required. 

\section{Acknowledgments}
George Webber acknowledges funding from the EPSRC Centre
for Doctoral Training in Smart Medical Imaging
[EP/S022104/1] and via a GSK Studentship. The authors declare no other competing interests.

\bibliographystyle{IEEEbib}
\bibliography{strings,refs}

\end{document}